\documentclass[conference]{IEEEtran}

\usepackage[T1]{fontenc}
\usepackage{cite}
\usepackage{amsmath,amssymb}
\usepackage{graphicx}
\usepackage{booktabs}
\usepackage{tabularx}
\usepackage[hidelinks]{hyperref}
\title{Physics-Informed Learning for Quadrotor Dynamics}
\author{
  \IEEEauthorblockN{Zikai Zhao}
  \IEEEauthorblockA{
    ZJU-UIUC Institute, Zhejiang University\\
    Haining, Zhejiang 314400, China\\
    zikai1.23@intl.zju.edu.cn
  }
  \and
  \IEEEauthorblockN{Chaoran Yuan}
  \IEEEauthorblockA{
    Center for Embedded \& Cyber-Physcial Systems, UC Irvine\\
    Irvine, CA 92697, USA\\
    chaory2@uci.edu
  }
  \and
  \IEEEauthorblockN{Fadi Kurdahi}
  \IEEEauthorblockA{
    Center for Embedded \& Cyber-Physcial Systems, UC Irvine\\
    Irvine, CA 92697, USA\\
    kurdahi@uci.edu
  }
}
\begin{document}
\maketitle

\begin{abstract}
A data-driven learned quadrotor dynamic model can predict force and torque based on features such as motor speeds and 
velocity, but the error in the prediction may accumulate over a long trajectory.
We examine several physical constraints to see if they can reduce the error which is accumulated
under long trajectories on the NeuroBEM flight dataset. 
Two models with comparable numbers of parameters, a temporal
Kolmogorov--Arnold network (HybridKAN) and a multilayer perceptron (MLP), are used to
predict the body-frame force and torque from recent motion and motor speeds.
We use three one-frame constraints and two forms of long-trajectory supervision to improve the model.
The force and torque constraints improved the local physical responses they
targeted, with mixed effects on endpoint position error. Across 13 held-out
flights, adding both the terminal-state loss and the velocity checkpoint
loss to the model with all three local constraints reduced mean 1-s
endpoint position error by 35.9\% for HybridKAN and 30.9\% for the MLP.
\end{abstract}


\section{Introduction}
Predicting quadrotor motion requires a dynamic model to predict the forces
and torques for every frames. Rotor drag affects tracking during high speed flight~\cite{faessler2018drag}, 
and during high-speed flight, aerodynamic interactions between the rotors and the airframe become more pronounced, 
making the resulting forces and torques difficult to predict accurately 
with simple analytical models~\cite{bauersfeld2021neurobem}. 
We therefore learn the body-frame forces and torques from flight data and see if the model can give a precise prediction.

In reality, it is more useful to predict a long-term trajectory instead of a
single frame. In open loop long-trajectory prediction, the estimation of wrench will also change the velocity and the angular velocity of the drone, which will be
used to predict the next wrench, so a small one-step error can accumulate over the prediction horizon, leading to significant errors in the endpoint prediction~\cite{venkatraman2015multistep,rao2024horizon}.
Also, a learned model may violate some physical relationships.
For example, at fixed body motion, increasing one rotor's
speed is expected to increase vertical thrust. A network trained on wrench
labels alone can violate that local relationship, and result in a decreasing
thrust, which will make the control of the quadrotor more difficult. While 
dynamic model only based on physical formulas may not be able to 
capture the hidden complex aerodynamic effects.
This raises a practical question: How to combine the physical knowledge
with model to have the ability to capture the complex aerodynamic effects 
and to give a more precise prediction of the trajectory while have a physically consistent prediction of the wrench.

This paper constructs a physics-informed learning framework for
quadrotor dynamics. In the full physics-informed (Full PI) configuration, hard symmetry projection
enforces left--right reflection symmetry of the predicted force and torque. 
A monotonicity loss encourages thrust to increase with rotor speed, and
a zero-state loss encourages zero force and torque at rest with the motors off.
The models are also supervised on terminal position, attitude,
and angular velocity, and on velocity errors at selected rollout checkpoints.
We compare the contribution of a constraint when it is introduced on its own
and when it is removed from the combined objective.

\section{Related Work}

One way to model quadrotor aerodynamics is to learn a correction to a
physical model. NeuroBEM combines blade element momentum (BEM) theory with a
learned residual predicted by a temporal convolutional network (TCN)~\cite{bauersfeld2021neurobem}. Torrente
et al.~\cite{torrente2021mpc} used Gaussian processes to estimate the
residual forces of a nominal quadrotor model for trajectory tracking.
In our model, it is found that the BEM physical model does not give a precise prediction
of the torque of the model in our preliminary experiments. So our network predicts the full force and torque directly.

Saviolo et al.~\cite{saviolo2022temporal} combined rigid-body
dynamics with the training of a TCN for
quadrotors by penalizing deviations from the linear and angular
accelerations predicted by a nominal model.
In the broader machine learning literature besides drone dynamics, Monteiro et al.~\cite{monteiro2022monotonicity}
studied gradient penalties for encouraging monotonicity at sampled
inputs. Puny et al.~\cite{puny2022frame} studied how averaging over symmetry
transformations can enforce equivariance. One of our symmetric constraints, hard projection, is realized by averaging the wrench
predictions for the original and mirrored inputs after transforming the
mirrored prediction back to the original body frame.

Based on their ideas, in our quadrotor model, we use a gradient penalty to encourage vertical
force to increase with rotor speed, and compare four
ways to incorporate left--right symmetry. We also test a zero-state loss
that penalizes nonzero wrench for a stationary vehicle with its motors off.
We evaluate how each constraint affects position error during open-loop
prediction.
Rao et al.~\cite{rao2024horizon} studied how input history, network
architecture, and multi-step training affect long-horizon quadrotor
prediction. We focus on what the model should learn along a rollout:
once terminal position, attitude, and angular velocity are supervised,
how much does additional velocity supervision at intermediate steps
improve the predicted trajectory? We test this question on a temporal
HybridKAN based on Kolmogorov--Arnold networks~\cite{liu2025kan} and
an MLP of comparable size.

\section{Problem Formulation}
\subsection{Dataset and Platform Overview}
\label{sec:dataset_overview}

This study uses the publicly available NeuroBEM dataset~\cite{bauersfeld2021neurobem}
to investigate learned quadrotor dynamics. This dataset contains 75 minutes
of real flight data with released measurements of position, attitude,
body-frame velocity and acceleration, angular velocity and angular
acceleration, four individual motor speeds and their derivatives, and
battery voltage~\cite{neurobemdata}. The processed NeuroBEM data used in
this study comprise 95 source flights and 247 CSV segments. The dataset
is partitioned by original source flight, with all segments belonging to
the same flight assigned to a single subset. The 13 source flights
represented in the official test segment list~\cite{neurobemtest} are
retained for testing. Among the remaining 82 flights, 19 are selected for
validation using a fixed partition seed of 42, and the remaining 63 are
used for training. 

The predicted wrench is subsequently used to propagate the vehicle state
under recorded motor inputs, giving a predicted trajectory with recorded motor speeds.
Then we can compare the predicted trajectory with the recorded trajectory to 
see how well the model can predict the trajectory. 

\subsection{Quadrotor Dynamics and Coordinate Conventions}
\label{sec:quadrotor_dynamics}

\begin{figure}[ht]
  \centering
  \includegraphics[width=\linewidth]{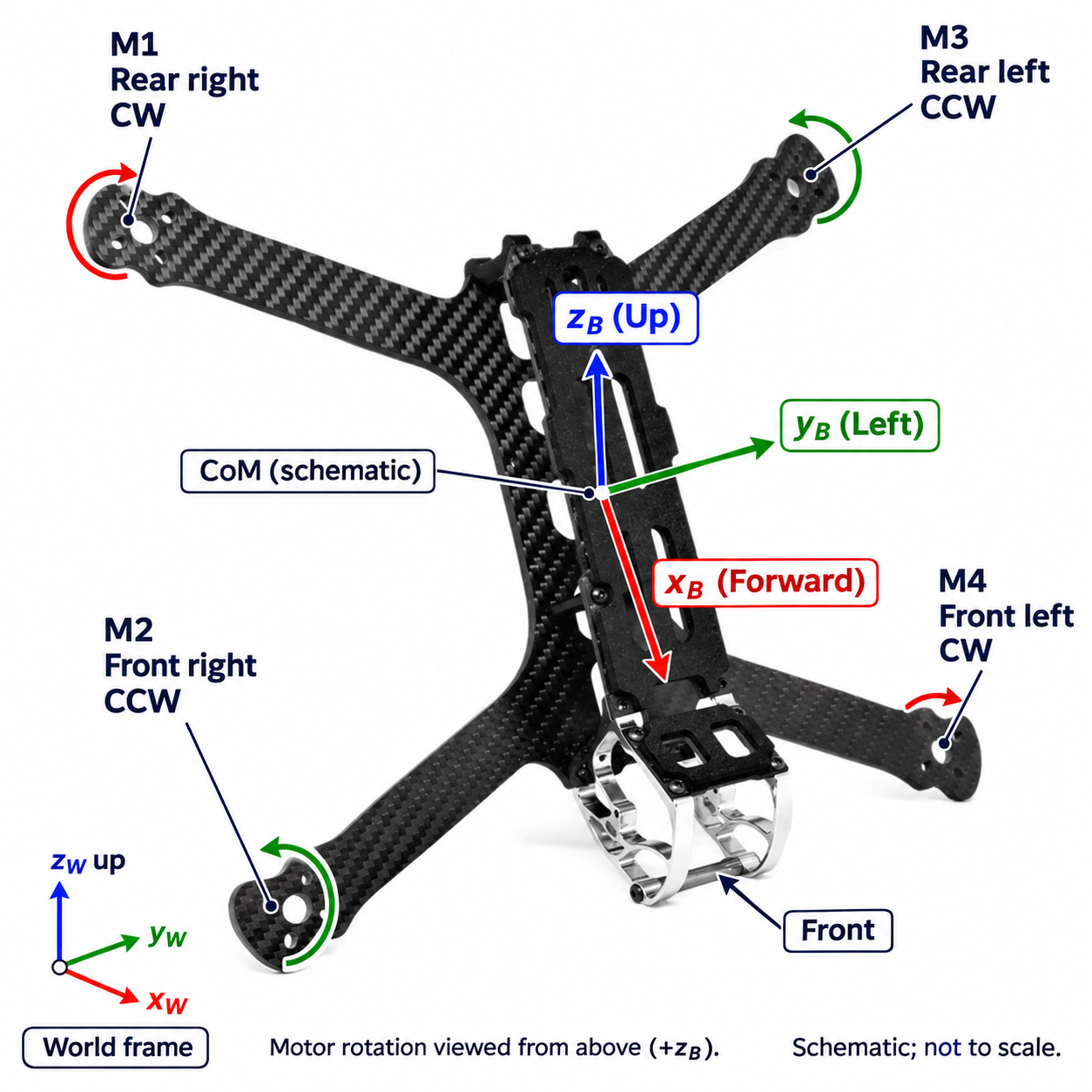}
  \caption{Body axes and motor numbering.}
  \label{fig:overview}
\end{figure}

We model the quadrotor as a rigid body with six degrees
of freedom: three translations and three rotations. 
Following the NeuroBEM
convention~\cite{bauersfeld2021neurobem}, the body-frame
$x$-, $y$-, and $z$-axes point forward, leftward, and
upward, respectively (Fig.~\ref{fig:overview}). The dataset numbers the motors
rear right, front right, rear left, and front left~\cite{neurobemdata}.

We predict the three components of force and the three components of torque
as a body-frame wrench. Integrating this wrench gives the open-loop trajectory.
\begin{equation}
    \mathbf{y}
    =
    \begin{bmatrix}
        \mathbf{F}_{drone}\\
        \boldsymbol{\tau}_{drone}
    \end{bmatrix}
    \in\mathbb{R}^{6}
    \label{eq:wrench_definition}
\end{equation}
Each input window contains a 19-frame history together with the current frame, with 22 features per frame. 
The 22 input features are listed in Table~\ref{tab:input_features}, combined with ten measured inputs
and the twelve features derived from them.
These samples covered approximately
$50\,\mathrm{ms}$ of flight history at the nominal sampling
rate of $400\,\mathrm{Hz}$.
The history of body motion and motor speeds may help the model capture complex aerodynamic relationships 
between these inputs and the resulting forces and torques.

\begin{table}[ht]
\centering
\caption{Input features before normalization}
\label{tab:input_features}
\small
\setlength{\tabcolsep}{4pt}
\renewcommand{\arraystretch}{1.25}

\begin{tabularx}{\linewidth}{
    @{}
    c
    >{\raggedright\arraybackslash}p{0.25\linewidth}
    >{\raggedright\arraybackslash}X
    @{}
}
\toprule
Indices & Feature & Definition \\
\midrule

1--3
& Body-frame angular velocity
& $\omega_x,\omega_y,\omega_z$ \\

4--6
& Body-frame linear velocity
& $v_x,v_y,v_z$ \\

7--10
& Motor angular velocities
& $\Omega_1,\Omega_2,\Omega_3,\Omega_4$ \\

11
& Horizontal speed magnitude
& $s=\sqrt{v_x^2+v_y^2}$ \\

12
& Yaw-rate--horizontal-speed product
& $\omega_z s$ \\

13--15
& Finite-difference velocity derivatives
& $\displaystyle
   \begin{aligned}
   d_{i,k}
   &=\frac{v_{i,k}-v_{i,k-1}}{t_k-t_{k-1}},\\
   &\qquad i\in\{x,y,z\}
   \end{aligned}$ \\

16--18
& Angular velocity--linear velocity cross product
& $\begin{aligned}
   c_x &= \omega_y v_z-\omega_z v_y,\\
   c_y &= \omega_z v_x-\omega_x v_z,\\
   c_z &= \omega_x v_y-\omega_y v_x
   \end{aligned}$ \\

19
& Collective motor combination
& $\begin{aligned}
   u_{\mathrm{col}}
   &= \Omega_1^2+\Omega_2^2\\
   &\quad+\Omega_3^2+\Omega_4^2
   \end{aligned}$ \\

20
& Roll motor combination
& $\begin{aligned}
   u_{\mathrm{roll}}
   &= -\Omega_1^2-\Omega_2^2\\
   &\quad+\Omega_3^2+\Omega_4^2
   \end{aligned}$ \\

21
& Pitch motor combination
& $\begin{aligned}
   u_{\mathrm{pitch}}
   &= \Omega_1^2-\Omega_2^2\\
   &\quad+\Omega_3^2-\Omega_4^2
   \end{aligned}$ \\

22
& Yaw motor combination
& $\begin{aligned}
   u_{\mathrm{yaw}}
   &= \Omega_1^2-\Omega_2^2\\
   &\quad-\Omega_3^2+\Omega_4^2
   \end{aligned}$ \\

\bottomrule
\end{tabularx}

\vspace{3pt}
\begin{minipage}{\linewidth}
\end{minipage}
\end{table}
\subsection{Open-Loop State Propagation}
We evaluate the trajectory prediction accuracy of the
learned dynamics model using open-loop rollouts.
During each rollout, the motor angular velocities follow
the recorded dataset, while the other features listed in
Table~\ref{tab:input_features} are reconstructed from
the recursively predicted states. Then we can predict a trajectory based on the recorded motor speeds.

The predicted positions at
$0.1$, $0.2$, $0.5$, and $1.0\,\mathrm{s}$
are compared with the corresponding recorded positions
to evaluate the efficiency of the model.

To obtain these predictions, the random choosing trajectory without overlapping with any other test trajectory is initialized
with the recorded state, with a history of 19 frames of features.
The model-predicted forces and torques are then
recursively integrated to advance the state.
Specifically, at propagation step $k$, the predicted
world-frame acceleration and body-frame angular
acceleration are computed as follows. 
\begin{equation}
\begin{aligned}
\hat{\mathbf a}_k^{W}
&=
\frac{1}{m}
\mathbf R(\hat{\mathbf q}_k)\hat{\mathbf F}_k^{B}
+\mathbf g^{W},\\
\hat{\boldsymbol\alpha}_k^{B}
&=
\mathbf J^{-1}
\left[
\hat{\boldsymbol\tau}_k^{B}
-
\hat{\boldsymbol\omega}_k^{B}
\times
\left(\mathbf J\hat{\boldsymbol\omega}_k^{B}\right)
\right],
\end{aligned}
\label{eq:rollout_acceleration}
\end{equation}
where W refers to world frame, B refers to the drone frame, $\mathbf R(\hat{\mathbf q}_k)$ maps body-frame
vectors to the world frame, and $m$ and $\mathbf J$
denote the vehicle mass and inertia matrix.

The velocities and position are updated as
\begin{equation}
\begin{aligned}
\hat{\mathbf v}_{k+1}^{W}
&=
\hat{\mathbf v}_k^{W}
+\Delta t_k\hat{\mathbf a}_k^{W},\\
\hat{\boldsymbol\omega}_{k+1}^{B}
&=
\hat{\boldsymbol\omega}_k^{B}
+\Delta t_k\hat{\boldsymbol\alpha}_k^{B},\\
\hat{\mathbf p}_{k+1}^{W}
&=
\hat{\mathbf p}_k^{W}
+\frac{\Delta t_k}{2}
\left(
\hat{\mathbf v}_k^{W}
+\hat{\mathbf v}_{k+1}^{W}
\right).
\end{aligned}
\label{eq:rollout_state_update}
\end{equation}
Attitude is updated using the average angular velocity:
\begin{equation}
\begin{aligned}
\Delta\boldsymbol\theta_k
&=
\frac{\Delta t_k}{2}
\left(
\hat{\boldsymbol\omega}_k^{B}
+\hat{\boldsymbol\omega}_{k+1}^{B}
\right),\\
\hat{\mathbf q}_{k+1}
&=
\operatorname{normalize}
\left(
\hat{\mathbf q}_k
\otimes
\operatorname{Exp}_{q}
(\Delta\boldsymbol\theta_k)
\right),
\end{aligned}
\label{eq:rollout_attitude_update}
\end{equation}
where $\operatorname{Exp}_{q}$ maps a rotation vector
to a unit quaternion and $\otimes$ denotes quaternion
multiplication. The incremental rotation acts on the right because
angular velocity is expressed in body coordinates~\cite{sola2017quaternion}.

The propagated states and recorded motor angular
velocities are then used to as the new input
features and be used to predict the next states.
This process is repeated until the desired time is reached, with time step of 2.5 ms.
During the open-loop rollout, the model is not corrected by any controllers or feedback from 
the recorded trajectory, so the error may accumulate over time.
\section{Physics-Informed Learning Network}
\label{sec:learning_framework}

\subsection{Two Model Architectures and Supervised Wrench Loss}
\label{sec:wrench_architectures}

To evaluate how physical constraints affect different architectures, we
evaluate them on the standard flat MLP and a temporal HybridKAN. We
include HybridKAN because KANs have shown promise in scientific
function approximation~\cite{liu2025kan}. Both models receive the same
input histories and have comparable numbers of parameters.

The MLP flattens the $20\times22$ input history into 440 features and uses the dense topology
\begin{equation}
440\longrightarrow512\longrightarrow320\longrightarrow64\longrightarrow6.
\end{equation}
Each hidden linear layer is followed by a LeakyReLU activation with
negative slope 0.2. 

The temporal HybridKAN combines a temporal convolutional
encoder with KAN mappings~\cite{liu2025kan}.
The output of the TCN is then concatenated with the normalized
latest-frame 22 features and passed to a shared KAN mapping,
followed by separate force and torque heads.
Each numerical KAN edge combines a SiLU base function
with a trainable B-spline expansion.
Table~\ref{tab:method_kan} summarizes the architecture of the
HybridKAN network used in our experiments. Each convolution and the
linear projection use LeakyReLU with a negative slope of $0.2$.

\begin{table}[t]
\centering
\caption{Temporal HybridKAN architecture}
\label{tab:method_kan}
\small
\setlength{\tabcolsep}{5pt}
\begin{tabular}{@{}ll@{}}
\toprule
Component & Configuration \\
\midrule
Input window & $20$ frames $\times$ $22$ features \\
Conv1D 1 & $22\to32$ channels, kernel $7$ \\
Conv1D 2 & $32\to32$ channels, kernel $5$ \\
Stride / dilation / padding & $1\,/\,1\,/\,0$ \\
Temporal length & $20\to14\to10$ \\
Flatten + linear projection & $32\times10\to320\to132$ \\
Latest-frame concatenation & $132+22=154$ \\
\midrule
Shared KAN & $154\to220$ \\
Force KAN head & $220\to46\to3$ \\
Torque KAN head & $220\to3$ \\
Grid / spline order & $G=3,\ k=3$ \\
Trainable parameters & 410,868 \\
\bottomrule
\end{tabular}
\end{table}

For each output group $g\in\{F,\tau\}$ and body axis $j\in\{x,y,z\}$,
we compute the mean squared error (MSE) over a batch of $B$ samples:
\begin{equation}
\mathrm{MSE}_{g,j}
= \frac{1}{B}\sum_{b=1}^{B}
  \left(\frac{e_{g,b,j}}{s_g}\right)^2,
\end{equation}
where $s_F=0.5\,\mathrm{N}$ and $s_\tau=0.01\,\mathrm{N\,m}$.
The vertical force is the most important force given that in the drone frame, most of the force
is along the z axis, so we give it a higher weight in the loss function. The total normalized loss for force and torque can be
calculated as follows:
\begin{align}
\ell_F &= \mathrm{MSE}_{F,x}+\mathrm{MSE}_{F,y}+3\,\mathrm{MSE}_{F,z},\\
\ell_\tau &= \mathrm{MSE}_{\tau,x}+\mathrm{MSE}_{\tau,y}+\mathrm{MSE}_{\tau,z}.
\end{align}
Both architectures use the supervised wrench loss
$\mathcal L_{\mathrm{data}}=0.45\,\ell_F+0.55\,\ell_\tau$.
Training with this loss alone gives the data-only baseline for each
architecture.

\subsection{Physical information of our model}
\subsubsection{Physical Constraints on Predicted Forces and Torques}
\label{sec:local_physical_constraints}

\paragraph{Monotonicity loss}

With body motion and the other rotor speeds held fixed, we expect the
predicted vertical force to be nondecreasing with each rotor's speed.
We encourage this behavior with a gradient penalty~\cite{monteiro2022monotonicity}
on negative values of $dF_z/d\Omega_i$ at sampled inputs. Since
$\Omega_i$ enters the model both directly and through the derived motor
features, we compute this derivative using the chain rule.

Let $D_i$ denote the contribution through the four motor combinations
$u$ in Table~\ref{tab:input_features} from 19 to 22. Their sign coefficients
$r_i$, $p_i$, and $y_i$ are specified by the roll, pitch, and yaw rows.
The derivative at the current frame is
\begin{equation}
\begin{aligned}
\frac{dF_z}{d\Omega_i}
 &= \frac{\partial F_z}{\partial\Omega_i}+2\Omega_i D_i,\\
D_i &= \frac{\partial F_z}{\partial u_{\mathrm{col}}}
     +r_i\frac{\partial F_z}{\partial u_{\mathrm{roll}}}
     +p_i\frac{\partial F_z}{\partial u_{\mathrm{pitch}}}
     +y_i\frac{\partial F_z}{\partial u_{\mathrm{yaw}}}.
\end{aligned}
\end{equation}

$\tau_{mono}$ serves as a threshold and can be changed based on the dataset and the application. 
In this application, $\tau_{mono}$ is set to be zero to encourage the model to always be monotonic with respect to the rotor speed.

\begin{equation}
\mathcal{L}_{\mathrm{mono}}
=
\frac{1}{4B}
\sum_{b=1}^{B}
\sum_{i=1}^{4}
\left[
\max\left(
-\frac{dF_z^{(b)}}{d\Omega_i^{(b)}}
-\tau_{\mathrm{mono}},
0
\right)
\right]^2.
\end{equation}

This constraint therefore accounts for both the direct effect of each rotor speed and its indirect effect through the derived motor-control features.
\paragraph{Zero-state loss}
Let $\mathbf{x}^{(0)}$ denote an all-zero input history for a stationary
vehicle with its motors off. The zero-state loss penalizes any predicted
force or torque for this input:

\begin{equation}
\mathcal{L}_{\mathrm{zero}}
=
\frac{1}{B}
\sum_{b=1}^{B}
\left\|
f_{\theta}\left(\mathbf{x}^{(0,b)}\right)
\right\|_2^2.
\end{equation}

\paragraph{symmetry information}
As the Fig~\ref{fig:overview} shown, the drone itself is symmetric along its x axis but not symmetric along its y axis. That means if we shift the input left and right
the output should also produced an output that shifts its left and right.
Let $X$ denote an input history and $\mathcal{M}$ is a matrix that $\mathcal{MX}$ is the symmetric input history. 
We exchange motors 1 and 3, and motors 2 and 4.
Under this reflection, the result should also be symmetric and the reflection matrix of the results is shown as follows:
\begin{equation}
S_F=\operatorname{diag}(1,-1,1), \qquad
S_\tau=\operatorname{diag}(-1,1,-1).
\end{equation}
Let $f_\theta(X)$ denote the raw wrench prediction in physical
units, $\mathbf{u}_\theta(X)$ its torque component, and
$S_y=\operatorname{blkdiag}(S_F,S_\tau)$ the reflection of the
complete wrench.
To add this symmetry information, we found several possible ways to realize it and each may have different results based on the dataset and the
exact application.

\emph{Bidirectional consistency.}
Our initial formulation penalized disagreement between the wrench
predicted for a reflected history and the reflection of the
original wrench prediction:
\begin{equation}
\ell_{\mathrm{self}}
=d_{\mathrm{legacy}}\!\left(
f_\theta(\mathcal{M}X),\,S_y f_\theta(X)
\right).
\end{equation}
In the following formulas, $d_{\mathrm{legacy}}$ measures how far
the prediction for the mirrored input deviates from its target.
The gradients can be passed through boths way of predictions, the results of the model will be changed
in both ways to meet the requirement for symmetry.

\emph{Stop-gradient consistency.}
An alternative uses the reflected original wrench prediction
as a fixed target during each backward pass:
\begin{equation}
\ell_{\mathrm{detach}}
=d_w\!\left(
f_\theta(\mathcal{M}X),\,
\operatorname{sg}\!\left[S_y f_\theta(X)\right]
\right).
\end{equation}
The operator $\operatorname{sg}$ denotes that for the symmetric results, there is no gradients flow through it. 
Only the mirrored prediction receives a direct gradient from
this term. But the two branches share parameters, so the
update can still change the prediction on the original input.

\emph{Mirrored-label supervision.}
Instead of taking the target from the model, we construct it
from the reference wrench
$\mathbf w^{*}=[(\mathbf F^{*})^\top,
(\boldsymbol\tau^{*})^\top]^\top$:
\begin{equation}
\ell_{\mathrm{mirror}}
=d_w\!\left(
f_\theta(\mathcal{M}X),\,S_y\mathbf w^{*}
\right).
\end{equation}
The original history is supervised by its recorded label,
while the reflected history is supervised by the reflection
of that label. The mirrored target therefore remains fixed
as the model is trained.

\emph{Hard symmetry projection.}
Averaging over a group yields an equivariant predictor~\cite{puny2022frame}.
For the left--right reflection, the group contains the identity and the
reflection, giving the wrench projection
\begin{equation}
\widehat{\mathbf w}_\theta(X)
=
\frac{1}{2}\left[
f_\theta(X)+S_y f_\theta(\mathcal{M}X)
\right].
\label{eq:method_wrench_projection}
\end{equation}
Writing $f_{\theta,F}(X)$ for the force component of
$f_\theta(X)$, the force and torque projections are
\begin{align}
\widehat{\mathbf F}_\theta(X)
&=
\frac{1}{2}\left[
f_{\theta,F}(X)
+S_F f_{\theta,F}(\mathcal{M}X)
\right],
\label{eq:method_force_projection}
\\
\widehat{\boldsymbol\tau}_\theta(X)
&=
\frac{1}{2}\left[
\mathbf u_\theta(X)
+S_\tau\mathbf u_\theta(\mathcal{M}X)
\right].
\label{eq:method_torque_projection}
\end{align}
Since $\mathcal{M}^2=I$ and $S_y^2=I$,
the fully projected wrench satisfies
\begin{equation}
\widehat{\mathbf w}_\theta(\mathcal{M}X)
=S_y\widehat{\mathbf w}_\theta(X)
\end{equation}
Thus, if we take the symmetric input, the output will
always give a symmetric output. So, we write this physical
information into our model without adding any loss function, and the
learned model does not need to change to meet the requirement
for symmetry.

\subsection{Trajectory Supervision}
\label{sec:trajectory_supervision}

Now we use the recorded motor speed to do the open-loop rollout. After predicting the wrench, the predicted wrench is used to calculate the next state. 
And the next state with the recorded motor speed is used to predict the next wrench.
It is continued for 0.2s, 0.5s and 1s to get the predicted trajectory.

The first half of the training rollout is used as a burn-in period,
during which the model rolls out freely and accumulates its own
prediction errors. At the midpoint, we detach the
predicted state and use it to initialize the second half. This preserves
the accumulated state error while truncating backpropagation at the
midpoint. We expect the model to learn to correct its own errors 
during the second half of the rollout.
\paragraph{Terminal-state loss}
The terminal-state loss compares the predicted position, attitude, and body
angular velocity at the end of the rollout with their recorded values.
\begin{equation}
\label{rollout loss}
\begin{aligned}
\mathcal{L}_{\mathrm{terminal}}
=
\Bigg[
&\frac{\left\|\mathbf{p}_{H}-\mathbf{p}_{H}^{*}\right\|^{2}}{s_{p}^{2}}
+
0.5
\frac{d\!\left(\mathbf{q}_{H},\mathbf{q}_{H}^{*}\right)}{s_{q}^{2}}
\\
&+
0.25
\frac{\left\|\boldsymbol{\omega}_{H}-\boldsymbol{\omega}_{H}^{*}\right\|^{2}}{s_{\omega}^{2}}
\Bigg].
\end{aligned}
\end{equation}
The attitude distance is defined as
\begin{equation}
d(\mathbf{q},\hat{\mathbf{q}})
=
4\left(1-\left(\mathbf{q}^{\top}\hat{\mathbf{q}}\right)^{2}\right).
\end{equation}
The terminal term is evaluated once per rollout. Its overall weight is
applied in Eq.~\eqref{total loss}.
\begin{table}[!t]
\centering
\caption{HybridKAN rollout horizons, burn-in, and scales}
\label{tab:train_scales}
\small
\begin{tabular}{@{}lrrr@{}}
\toprule
Horizon (s) & 0.20 & 0.50 & 1.00 \\
\midrule
Burn-in (s) & 0.10 & 0.25 & 0.50 \\
Position $s_p$ (m) & 0.0125 & 0.21 & 1.60 \\
Linear velocity $s_v$ (m/s) & 0.15 & 0.80 & 3.00 \\
Attitude $s_q$ (rad) & 0.080 & 0.38 & 1.05 \\
Angular velocity $s_\omega$ (rad/s) & 0.28 & 0.62 & 1.88 \\
\bottomrule
\end{tabular}
\end{table}

\paragraph{Velocity checkpoint loss}
We not only want our model gives a precise endpoint, we also need our model to give a precise velocity and
angular velocity during the whole trajectory.
The velocity checkpoint loss compares recursively propagated linear
and angular velocities with their labels at selected checkpoints.
At checkpoint $k$, linear-velocity errors are evaluated in
the world frame, whereas angular-velocity errors are evaluated
using body-frame components:
\begin{equation}
\begin{aligned}
\mathbf e^v_{b,k}
&=\widehat{\mathbf v}_{W,b,k}-\mathbf v^{*}_{W,b,k},\\
\mathbf e^\omega_{b,k}
&=\widehat{\boldsymbol\omega}_{B,b,k}
-\boldsymbol\omega^{*}_{B,b,k}.
\end{aligned}
\end{equation}
The reference world-frame velocity is obtained from the
recorded body-frame velocity using the reference attitude:
$\mathbf v^{*}_{W,b,k}
=R(\mathbf q^{*}_{b,k})\mathbf v^{*}_{B,b,k}$.
Angular velocities are compared directly in their respective
body-coordinate representations, without an additional
rotation into the world frame.

In the second half interval, linear velocity is sampled
every 10 integration steps and angular velocity every
20 steps.

Let $\mathcal C_{v,b}$ and $\mathcal C_{\omega,b}$ denote
these sets for rollout sample $b$.

With the horizon-dependent scales $s_v(T_b)$ and
$s_\omega(T_b)$ in Table~\ref{tab:train_scales}, we apply
the Smooth L1 penalty in case the difference is too large, which is defined as follows:
\begin{equation}
\rho_\beta(z)=
\begin{cases}
\dfrac{z^2}{2\beta}, & |z|<\beta,\\[4pt]
|z|-\dfrac{\beta}{2}, & |z|\geq\beta,
\end{cases}
\qquad \beta=0.1.
\end{equation}

For a rollout batch of size $B_r$, the checkpoint losses are
\begin{align}
\mathcal L_v^{\mathrm{cp}}
&=
\frac{1}{B_r}\sum_{b=1}^{B_r}
\frac{1}{|\mathcal C_{v,b}|}
\sum_{k\in\mathcal C_{v,b}}
\frac{1}{3}\sum_{j=1}^{3}
\rho_\beta\!\left(
\frac{e^v_{b,k,j}}{s_v(T_b)}
\right),
\\
\mathcal L_\omega^{\mathrm{cp}}
&=
\frac{1}{B_r}\sum_{b=1}^{B_r}
\frac{1}{|\mathcal C_{\omega,b}|}
\sum_{k\in\mathcal C_{\omega,b}}
\frac{1}{3}\sum_{j=1}^{3}
a_j\,\rho_\beta\!\left(
\frac{e^\omega_{b,k,j}}{s_\omega(T_b)}
\right),
\end{align}
where $\mathbf a=(1,1,0.25)$.

Each rollout is averaged over its own checkpoints before
averaging over the batch.

The velocity checkpoint loss is
\begin{equation}
\mathcal L_{\mathrm{cp}}
=
\mathcal L_v^{\mathrm{cp}}
+0.25\,\mathcal L_\omega^{\mathrm{cp}}.
\end{equation}
This term supervises the integrated velocity states at
intermediate checkpoints and at the final step, while
Eq.~\eqref{rollout loss} provides terminal-state
supervision.
\subsection{Combined Training Loss function}
\label{sec:combined_training_objective}
Based on the discussion of all the former equations, we can get the total loss function as Equation
~\eqref{total loss}
\begin{equation}
\begin{aligned}
\label{total loss}
\mathcal L_{\mathrm{full}}={}&\mathcal L_{\mathrm{data}}
 +\lambda_{\mathrm{mono}}\mathcal L_{\mathrm{mono}}
 +\lambda_{\mathrm{zero}}\mathcal L_{\mathrm{zero}}\\
 &+\lambda_{\mathrm{symmetry}}\mathcal L_{\mathrm{symmetry}}\\
 &+\lambda_{\mathrm{terminal}}\mathcal L_{\mathrm{terminal}}
 +\lambda_{\mathrm{cp}}\mathcal L_{\mathrm{cp}}.
\end{aligned}
\end{equation}

\begin{table}[ht]
\centering
\caption{Full PI loss weights after warm-up and ramping}
\label{tab:loss_weights}
\small
\begin{tabular}{@{}llc@{}}
\toprule
Loss term & Coefficient & Value \\
\midrule
Supervised wrench & --- & $1$ \\
Monotonicity loss & $\lambda_{\mathrm{mono}}$
             & $8.5\times10^{6}$ \\
Zero-state loss & $\lambda_{\mathrm{zero}}$ & $0.05$ \\
Symmetry & $\lambda_{\mathrm{symmetry}}$ & $0$ \\
Terminal-state loss & $\lambda_{\mathrm{terminal}}$ & $0.015$ \\
Velocity checkpoint loss & $\lambda_{\mathrm{cp}}$ & $0.015$ \\
\bottomrule
\end{tabular}
\end{table}

Here we use the hard projection introduced before. Thus the model will be symmetric and the weight for this term will be zero.
The other weight that in our Physical learning are shown in the Table~\ref{tab:loss_weights}.
\section{Evaluation of Physical Constraints}
\subsection{Evaluation Protocol}
\label{sec:evalprotocol}
We evaluate fixed epoch-60 checkpoints for training seeds 1, 2, and 3.
Each seed and configuration uses the same 20 nonoverlapping rollout starting points per flight, 
forming 260 test starts across 13 flights and
380 validation starts across 19 separate flights.
At horizon $T$, $\hat{\mathbf p}_{s,a}(T)$ and $\mathbf p_a^*(T)$
denote the predicted and recorded world-frame positions for seed $s$
and start $a$, respectively. The score for a complete test seed can be calculated as follows:
\begin{equation}
E_s(T)=\frac{1}{260}\sum_{a=1}^{260}
\bigl\|\hat{\mathbf p}_{s,a}(T)-\mathbf p_a^*(T)\bigr\|_2 .
\end{equation}
The tables report the mean $\pm$ sample standard deviation across training
seeds. For endpoint errors, only seeds that completed all 260 test starts
at the reported horizon are included. A mark of $2/3$ indicates two complete seeds.

\subsection{Choice of Symmetry Mechanism}

\begin{table}[!htbp]
\centering
\caption{1-s endpoint error with symmetry alone}
\label{tab:pi-addone-factor}
\small
\setlength{\tabcolsep}{2pt}
\begin{tabular}{@{}lcc@{}}
\toprule
component added & HybridKAN (m) & Flat MLP (m)\\
\midrule
Wrench supervision only & $1.1462\pm0.0256$ & $0.9711\pm0.0585$\\
\addlinespace
Hard projection  & $1.1740\pm0.0890$ & $0.9795\pm0.0491$\\
Bidirectional consistency & $1.1797\pm0.0666$ & $0.9392\pm0.0619$\\
Stop-gradient consistency & $1.1301\pm0.0086$ (2/3) & $0.9482\pm0.0725$\\
Mirrored-label supervision & $1.1735\pm0.0719$ & $0.9436\pm0.0614$\\
\bottomrule
\end{tabular}\par\smallskip
\begin{minipage}{.98\columnwidth}\footnotesize
For HybridKAN, stop-gradient consistency uses seeds 1 and 2. Seed 3 completed
259 of 260 test starts at 1\,s, the rest 1 fails due to high velocity and angular velocity. All symmetry variants act on both
force and torque.\end{minipage}
\end{table}

When only enabling the symmetry mechanism, the performance of the models
does not show a consistent improvement in both of them (Table~\ref{tab:pi-addone-factor}).
Although the hard projection slightly increased the mean one-second endpoint error
for both models when added to wrench supervision alone
(Table~\ref{tab:pi-addone-factor}), it reduced the error for both models
when the other Full PI terms were active (Table~\ref{tab:fwabl-sym}).

\begin{table}[!htbp]\centering
\caption{1-s endpoint error (m) by symmetry mechanism in Full PI}
\label{tab:fwabl-sym}
{\small\setlength{\tabcolsep}{3.1pt}
\begin{tabular}{@{}lcc@{}}\toprule
Symmetry mechanism & HybridKAN & Flat MLP\\\midrule
Symmetry off & $0.7406\pm 0.0194$ & $0.6735\pm 0.0192$ \\
\midrule
Bidirectional consistency & $0.7560\pm 0.0209$ & $0.6697\pm 0.0222$ \\
Stop-gradient consistency & $0.7582\pm 0.0305$ & $0.6817\pm 0.0295$ \\
Mirrored-label supervision & $0.7474\pm 0.0286$ & $0.6647\pm 0.0414$ \\
Hard projection & $0.7035\pm 0.0350$ & $0.6507\pm 0.0235$ \\
\bottomrule\end{tabular}}\end{table}
According the performance that hard projection has the lowest error in endpoint with a good prediction
of forces and torques (Tables~\ref{tab:fwabl-sym}--\ref{tab:wrench-mlp}).
Hard projection is chosen to be used as the symmetry mechanism in the following ablation studies.

\begin{table}[!t]
\centering
\caption{Single-frame wrench RMSE for HybridKAN}
\label{tab:wrench-kan}
\small
\setlength{\tabcolsep}{3pt}
\begin{tabular*}{\columnwidth}{@{\extracolsep{\fill}}lcc@{}}
\toprule
Symmetry mechanism & Force (N) & Torque (mN$\cdot$m) \\
\midrule
Symmetry off              & $0.2317 \pm 0.0044$          & $3.260 \pm 0.041$          \\
Bidirectional consistency    & $0.2316 \pm 0.0015$          & $3.246 \pm 0.042$          \\
Stop-gradient consistency & $0.2310 \pm 0.0039$          & $3.258 \pm 0.046$          \\
Mirrored-label supervision  & $\mathbf{0.2300} \pm 0.0031$ & $3.242 \pm 0.048$          \\
Hard projection  & $0.2373 \pm 0.0093$          & $\mathbf{2.837} \pm 0.075$ \\
\bottomrule
\end{tabular*}
\end{table}

\begin{table}[!t]
\centering
\caption{Single-frame wrench RMSE for the flat MLP}
\label{tab:wrench-mlp}
\small
\setlength{\tabcolsep}{3pt}
\begin{tabular*}{\columnwidth}{@{\extracolsep{\fill}}lcc@{}}
\toprule
Symmetry mechanism & Force (N) & Torque (mN$\cdot$m) \\
\midrule
Symmetry off              & $0.2288 \pm 0.0037$          & $4.053 \pm 0.016$          \\
Bidirectional consistency    & $0.2277 \pm 0.0024$          & $4.034 \pm 0.016$          \\
Stop-gradient consistency & $0.2286 \pm 0.0037$          & $4.043 \pm 0.024$          \\
Mirrored-label supervision  & $0.2274 \pm 0.0041$          & $4.030 \pm 0.015$          \\
Hard projection  & $\mathbf{0.2253} \pm 0.0025$ & $\mathbf{3.740} \pm 0.015$ \\
\bottomrule
\end{tabular*}
\end{table}

However, this approach requires an additional forward pass for the mirrored input, introducing computational overhead and reducing training efficiency.

\subsection{Individual Loss Effects}
\begin{figure}[!t]
\centering
\includegraphics[width=.86\columnwidth]{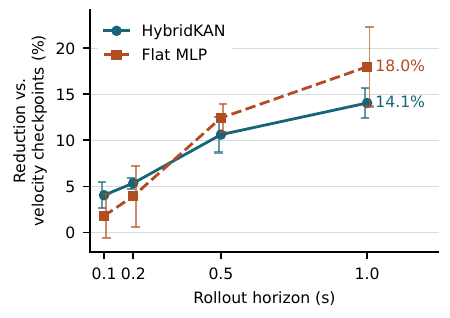}
\caption{Endpoint error reduction with terminal supervision relative to
velocity checkpoints, $100(1-E_{\rm terminal}/E_{\rm checkpoint})$
(mean $\pm$ SD across seeds).}
\label{fig:single-component}
\end{figure}

When each component was added to wrench supervision alone, the terminal-state
loss gave the lowest mean 1-s endpoint position error for both
HybridKAN (0.7832 m) and the flat MLP (0.6498 m). The velocity checkpoint
loss ranked second (Table~\ref{tab:addone-test-exact}). The gap
between them widened with the prediction horizon. From 0.1 to 1.0 s,
the mean within-seed reduction in endpoint error under terminal
supervision relative to velocity checkpoints grew from 4.0\% to 14.1\%
for HybridKAN and from 1.8\% to 18.0\% for the MLP
(Fig.~\ref{fig:single-component}). One relevant difference is that
the terminal-state loss directly penalizes accumulated position error,
whereas the velocity checkpoint loss acts on linear and angular velocities.

The local constraints had a clearer effect on the physical responses
they targeted. For HybridKAN, the monotonicity loss reduced the
fraction of negative vertical-force derivatives from 5.92\% to 0.025\%
across 80,000 validation checks per seed, even though the mean 1-s
endpoint error rose from 1.1462 to 1.1752 m. Similarly, the
zero-state loss reduced the predicted force norm on an all-zero
input history from 7.24 to 0.0035 N, while the endpoint error changed
only slightly, from 1.1462 to 1.1412 m. Across 20,000 test windows,
hard projection reduced the RMSE between the original and
reflected predictions (expressed in the same body frame) from $0.397$
to $3.0\times10^{-7}$\,N for force and from $3.08$ to
$9.9\times10^{-6}$\,mN$\cdot$m for torque, while the mean 1-s endpoint
error rose to 1.1740 m. 

\begin{table}[ht]\centering
\caption{1-s endpoint error (m) with one added component}
\label{tab:addone-test-exact}
{\footnotesize\setlength{\tabcolsep}{3.1pt}\begin{tabular}{@{}lcc@{}}\toprule
Added component & HybridKAN & Flat MLP\\\midrule
Wrench supervision only & $1.1462\pm 0.0256$ & $0.9711\pm 0.0585$\\
\midrule
Monotonicity loss & $1.1752\pm 0.0299$ & $0.9306\pm 0.0704$\\
Zero-state loss & $1.1412\pm 0.0350$ & $0.9051\pm 0.0389$\\
Hard projection & $1.1740\pm 0.0890$ & $0.9795\pm 0.0491$\\
Velocity checkpoint loss & $0.9116\pm 0.0358$ & $0.7951\pm 0.0793$\\
Terminal-state loss & $0.7832\pm 0.0177$ & $0.6498\pm 0.0292$\\
\bottomrule\end{tabular}}\par\smallskip
\end{table}

\subsection{Removing Components from Full PI}
Removing the terminal-state loss raised the mean 1-s endpoint error by
9.5\,cm for HybridKAN and 14.1\,cm for the MLP (Table~\ref{tab:symmetry}).
When terminal attitude and angular velocity remained supervised, removing
only terminal position cost 1.6 and 1.1\,cm, respectively. With the full
terminal-state loss in place, velocity checkpoints yielded a further mean
reduction of 0.93 and 1.35\,cm, respectively.

All three Full PI seeds completed every 1-s rollout. Without the
monotonicity loss, one HybridKAN seed failed to complete the evaluation
because its predicted linear and angular velocities grew excessively.
This suggests that monotonicity may help stabilize its rollouts. Removing
the zero-state loss lowered the mean error for both models, which possibly because the
zero-state loss is used to improve the model's performance under low-speed conditions, 
but the test-flight is under high-speed conditions.

\begin{table}[htbp]
    \centering
    \caption{1-s endpoint error (m) after removals from Full PI}
    \label{tab:symmetry}
    \begin{tabular}{@{}lcc@{}}
    
        \toprule
        Removed from Full PI & HybridKAN & Flat MLP \\
        \midrule
        None (Full PI)    & $0.7035 \pm 0.0350$ & $0.6507 \pm 0.0235$ \\
        \midrule
        Hard projection     & $0.7406 \pm 0.0194$ & $0.6735 \pm 0.0192$ \\
        Monotonicity loss      & $0.7179 \pm 0.0692$\,{\scriptsize(2/3)} & $0.6501 \pm 0.0249$ \\
        Zero-state loss   & $0.6900 \pm 0.0239$ & $0.6272 \pm 0.0366$ \\
        Terminal position only & $0.7190 \pm 0.0067$ & $0.6619 \pm 0.0137$ \\
        Velocity checkpoint loss    & $0.7128 \pm 0.0449$ & $0.6643 \pm 0.0268$ \\
        Terminal-state loss    & $0.7982 \pm 0.0470$ & $0.7912 \pm 0.0315$ \\
        \midrule
        Both trajectory losses   & $1.0983 \pm 0.0934$ & $0.9420 \pm 0.0210$ \\
        \bottomrule
    \end{tabular}
\end{table}

\section{Discussion and Conclusion}
Precise prediction of the wrench is important but may not be sufficient for accurate trajectory prediction.
For our experiments, the addition of several physical constraints may harm the performance of the
wrench prediction but improve the trajectory prediction. This may due that our prediction may have a 
stable bias that under long-term prediction, the bias will accumulate and lead to a large error.

The physical constraints on predicted forces and torques may not improve the model when they are used alone,
but when they are combined, the model can achieve a better performance in both wrench prediction and trajectory prediction,
with better physical consistency. 

These findings are limited to open-loop predictions of up to one second on a single quadrotor under recorded motor inputs.

\bibliographystyle{IEEEtran}
\bibliography{references}
\end{document}